\documentclass[letterpaper]{article} 
\usepackage[preprint]{aaai2027}  
\usepackage{times}  
\usepackage{helvet}  
\usepackage{courier}  
\usepackage[hyphens]{url}  
\usepackage{graphicx} 
\usepackage{natbib}  
\usepackage{caption} 
\usepackage{algorithm}
\usepackage{algorithmic}
\usepackage{amsmath}
\usepackage{booktabs}
\usepackage{makecell}
\usepackage{multirow}
\usepackage{amssymb} 
\usepackage[table]{xcolor}
\usepackage{listings}
\usepackage{soul}

\usepackage[most]{tcolorbox}
\usepackage{xcolor}
\usepackage{subcaption}

\definecolor{bg}{RGB}{230,235,250}
\definecolor{purple}{RGB}{130,90,170}
\definecolor{green}{RGB}{70,140,100}
\definecolor{orange}{RGB}{230,140,40}

\usepackage{newfloat}
\usepackage{listings}
\DeclareCaptionStyle{ruled}{labelfont=normalfont,labelsep=colon,strut=off} 
\floatstyle{ruled}
\newfloat{listing}{tb}{lst}{}
\floatname{listing}{Listing}
\definecolor{sqlkeywordpurple}{RGB}{111, 66, 193}
\lstdefinestyle{plainSQL}{
    language=SQL,
    basicstyle=\ttfamily\small,
    keywordstyle=\color{sqlkeywordpurple}\bfseries,
    frame=none,
    backgroundcolor=\color{gray!10},
    xleftmargin=0em,
    breaklines=true,
    columns=flexible,
    keepspaces=true,
    showstringspaces=false,
    numbers=none,
}

\title{Align-SQL: Aligning Schema and SQL Representations for Small-Model Text2SQL}
\author{
    Qin~Wang\textsuperscript{1},
    Youhuan~Li\textsuperscript{1},
    Zihui~Si\textsuperscript{1},\\
    Quanqing~Xu\textsuperscript{2},
    Chuanhui~Yang\textsuperscript{2},
    Peng~Peng\textsuperscript{1}
}
\affiliations{
    \textsuperscript{1}Hunan University\qquad
    \textsuperscript{2}OceanBase, Ant Group\\
    \{qinwang, liyouhuan, sizihui, hnu16pp\}@hnu.edu.cn\\
    \{xuquanqing.xqq, rizhao.ych\}@oceanbase.com
}

\usepackage{bibentry}

\begin{document}

\maketitle

\begin{abstract}
Recent LLM-based Text2SQL frameworks have achieved remarkable performance, yet their high inference latency and token costs pose significant barriers to practical deployment. Small open-source models offer a more cost-effective alternative, while they frequently suffer from inadequate schema grounding, leading to incorrect column-table associations and hallucinated schema elements. Existing approaches attempt to mitigate these issues through large-scale supervision, which however incurs expensive data construction and training overhead.
Nevertheless, we argue that effective schema grounding and SQL generation can be learned more efficiently by leveraging properly designed data representations. To this end, we propose \textbf{column-atomic binding} as an aligned representation foundation for both database schemas and SQL queries, explicitly binding each column to its corresponding table.
Building upon the column-atomic binding, we introduce two complementary representations: \textbf{F-Schema}, a flattened schema representation that enhances the model's comprehension of database structures, and \textbf{F-SQL}, a simplified SQL representation that eliminates redundant aliases and eases table-mapping resolution during generation.
With these representation-aligned data, we train our model \textbf{Align-SQL} using supervised fine-tuning (SFT) and reinforcement learning (RL) with a tailored reward function. Extensive experiments on seven datasets demonstrate that Align-SQL achieves superior performance over competitive baselines, while requiring significantly less synthetic training data and substantially lower computational overhead.
\end{abstract}


\section{Introduction}
Text2SQL translates natural language questions into SQL queries, enabling users to perform complex data queries without SQL expertise~\cite{shi2025survey, li2025graph, liu2025survey}. 
This task remains challenging because it requires models to simultaneously understand the intent of natural language, the structure of the database schema, and the SQL syntax.

\begin{figure}[!t]
\centering
\includegraphics[width=0.47\textwidth]{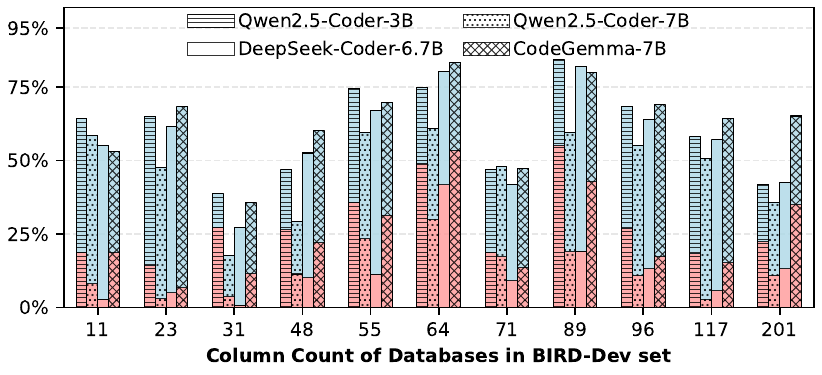}
\caption{Error rates of small models across all databases in the BIRD-Dev dataset. The red segment of each bar indicates the error rates for schema grounding, and the blue segments indicate those for the rest.}
\label{fig:motivation_syntax_error}
\end{figure}

Recent advances in agent-based frameworks have significantly improved Text2SQL performance by leveraging frontier models such as GPT~\cite{singh2025openai} and Gemini~\cite{comanici2025gemini}.
However, due to their prohibitive computational costs and stringent latency constraints, these frameworks face significant barriers to practical deployment in resource-constrained environments and real-time applications.
%
Small open-source models offer a promising lightweight alternative with much lower inference costs and memory footprints. Nevertheless, they consistently underperform compared to their larger counterparts. To bridge this gap, previous work has explored data augmentation~\cite{roziere2023code, li2023starcoder, li2024codes, gorti2025msc} and advanced training strategies, including reinforcement learning~\cite{ma2026sql, papicchio2025think2sql, pourreza2025reasoning}. While these approaches yield incremental gains, they typically rely on massive training corpora to learn robust mappings from database schemas and natural language questions to executable SQL queries.

The fundamental difficulty in Text2SQL originates from the inherent heterogeneity of its three constituent components. Natural language questions are semantically ambiguous and unstructured; database schemas offer two-dimensional structured representations of metadata; and SQL queries are highly formalized, demanding strict adherence to the syntax of a linear formal language. To bridge these gaps, a common strategy is to align their respective representations. Current research along this line generally falls into two categories: one enriches schema metadata and rewrites questions to strengthen the question-schema alignment~\cite{zhang2023act, chen2024open, zhang2024sqlfuse}, while the other employs retrieval-augmented few-shot learning to improve the question-SQL alignment\cite{xie2024decomposition, ren2024purple, xie2025opensearch}. However, despite these efforts, the representational gap between database schemas and SQL queries has received comparatively little attention.

Figure~\ref{fig:motivation_syntax_error} presents our error analysis of representative specialized small models for code generation (Qwen2.5-Coder-7B~\cite{hui2024qwen2}, DeepSeek-Coder-6.7B~\cite{guo2024deepseekcoderlargelanguagemodel} and CodeGemma-7B~\cite{zhao2024codegemma}) on the BIRD~\cite{li2023can} benchmark.
The results confirm that small models suffer from high error rates. In particular, according to our statistics, almost 35\% of errors are tied to schema grounding, including cases where models select columns from incompatible tables, as well as those that refer to schema elements not in the database.
Therefore, robust schema grounding remains a significant challenge for small model-based Text2SQL.

\begin{figure}[!bhpt]
\centering
\includegraphics[width=0.47\textwidth]{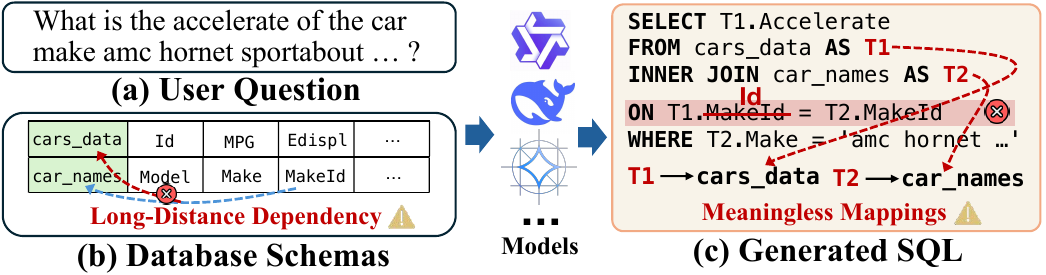}
\caption{An example of a schema grounding error. The \texttt{MakeId} column is incorrectly bound to table \texttt{T1} (i.e., \texttt{cars\_data}). The long-distance table-column dependencies and the AI-opaque column binding between \texttt{cars\_data} and \texttt{T1} could hinder schema grounding.}
\label{fig:motivation_sql}
\end{figure} 

Figure~\ref{fig:motivation_sql} demonstrates a concrete example of the schema grounding error that is commonly made by these specialized models.
Two factors may contribute to this error.
(1) One is that it is difficult for small models to recover structural relationships from long-distance dependencies in existing schema representations~\cite{sui2024table, lu2025large}. For example, the column \texttt{MakeId} is not explicitly or directly associated with the table \texttt{car\_names} (Figure~\ref{fig:motivation_sql}(b)). Due to the lack of long-distance dependency awareness, small models incorrectly bind the column \texttt{MakeId} to the table \texttt{cars\_data} instead, leading to a prediction error (Figure~\ref{fig:motivation_sql}(c)).
(2) The other is the frequent use of human-friendly but not AI-friendly table aliases (e.g., \texttt{T1} and \texttt{T2} in Figure~\ref{fig:motivation_sql}) in the SQL representation.
Actually, aliases are designed to facilitate human-authored SQL queries, but paradoxically impose additional comprehension costs on language models for schema grounding, as they lengthen the path distance for actual table-column binding.
Consequently, small model-based Text2SQL methods suffer from not only the long-distance table-column dependencies in the schema but also the AI-opaque column binding in SQL.

To this end, we introduce the \textbf{column-atomic binding}, a column representation that explicitly binds each column to its parent table in the form \texttt{table.column}. 
Both schema inputs and SQL queries are then rewritten in an aligned column-atomic representation space.
Specifically, we propose \textbf{F-Schema}, a flattened schema representation that encodes every column with column-atomic binding while flexibly incorporating data types, constraints, and rich descriptive metadata. 
The F-Schema makes column-table bindings explicit without any schema information loss, thereby providing a direct inductive bias for schema grounding.
In parallel, we design \textbf{F-SQL}, a complementary SQL format that removes redundant table aliases and requires all column references to follow the column-atomic binding convention. 

We train a new model Align-SQL with a two-phase strategy built upon column-atomic binding.
The first phase is SFT over the dataset aligned with column-atomic binding.
The second is a reinforcement learning stage using Group Relative Policy Optimization (GRPO)~\cite{shao2024deepseekmath} under our column-atomic binding, 
where we propose a new composite reward function that evaluates three aspects: 
(1) format conformity with F-SQL, (2) executability within a specified time, and (3) result correctness against ground-truth outputs. 

We conduct experiments over seven datasets, including four standard datasets and three robustness datasets. 
We train Align-SQL on two parameter scales, 3B and 7B, and we find that both of them substantially outperform all competing models.
Notably, Align-SQL-3B achieves an execution accuracy of 56.0\% on the BIRD-Dev dataset, and 66.4\% on the private BIRD-Test dataset.
Additionally, regarding schema grounding, Align-SQL consistently surpasses strong baselines with less synthetic data and lower computational costs, highlighting both efficiency and effectiveness. 

Our contributions are summarized as follows:
\begin{itemize}
\item We identify structural deficiencies in existing schema and SQL representations when applied to small model-based Text2SQL frameworks. 
To mitigate this, we propose a column-atomic binding mechanism, which explicitly anchors each column to its parent table, thereby resolving the ambiguity caused by linearized encodings.
\item With column-atomic bindings, we design F-Schema and F-SQL to reformulate legacy schemas and SQL queries, respectively, ensuring a consistent alignment between their representation spaces.
\item We train Align-SQL through SFT and GRPO with a composite reward function tailored to the F-SQL format.
\item Experiments on seven datasets show that Align-SQL effectively reduces schema grounding errors and surpasses competitive baselines, while requiring less synthetic training data and computational overhead.
\end{itemize}

\begin{figure*}[hptb]
\centering
\includegraphics[width=\textwidth]{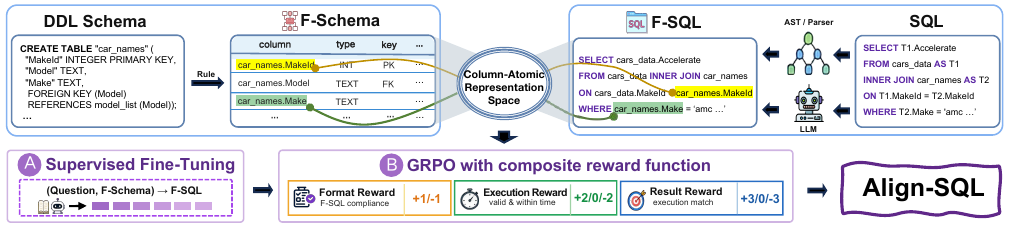}
\caption{Align-SQL framework.}
\label{pic:overview}
\end{figure*}

\section{Related Work}

\subsection{Text2SQL}
Early approaches to Text2SQL primarily rely on rule-based systems~\cite{mahmud2015rule, yu2020grappa} and pre-trained language models~\cite{hui2021improving, dou2022towards, li2023resdsql}. Representative techniques include schema-aware encoding~\cite{li2023graphix}, optimized attention mechanisms~\cite{gong2024graph}, and targeted decoding strategies~\cite{cao2023heterogeneous}, which often rely on graph structures. However, recent advances increasingly leverage closed-source LLMs. They widely employ in-context learning (ICL), wherein carefully designed prompts and demonstrations guide LLMs to generate SQL queries without updating model parameters. These methods encompass demonstration selection approaches, such as DAIL-SQL~\cite{gao2023text}, DEA-SQL~\cite{xie2024decomposition}, and PURPLE~\cite{ren2024purple}; decomposition-based frameworks, such as DIN-SQL~\cite{pourreza2023din} and ACT-SQL~\cite{zhang2023act}; multi-agent systems, including MAC-SQL~\cite{wang2025mac} and OpenSearch-SQL~\cite{xie2025opensearch}; and multi-path reasoning techniques, such as Chase-SQL~\cite{pourreza2024chase}, Agentar-Scale-SQL~\cite{wang2025agentar}, and DeepEye-SQL~\cite{li2025deepeye}.

\subsection{Small Language Models for Text2SQL}
Small language models (SLMs) have attracted growing interest due to their effective balance between efficiency and performance~\cite{van2025survey, subramanian2025small}. Existing efforts to enhance SLMs for Text2SQL predominantly follow three directions: (1) \textit{Domain pre-training}, which incorporates SQL-related data into code-specific models, such as CodeLLaMA~\cite{roziere2023code}, StarCoder~\cite{li2023starcoder}, and CodeS~\cite{li2024codes}, to establish a robust initialization; (2) \textit{Supervised fine-tuning}, which encompasses data-augmented methods like Symbol-LLM~\cite{xu2024symbolllmfoundationalsymbolcentricinterface}, StructLM~\cite{zhuang2024structlm}, XiYanSQL~\cite{gao2024preview}, and OmniSQL~\cite{li2025omnisql}, alongside multi-task strategies such as Msc-SQL~\cite{gorti2025msc} and ROUTE~\cite{qin2025route}; and (3) \textit{RL-based post-training}, which applies reinforcement learning optimization after SFT, as demonstrated by Reasoning-SQL~\cite{pourreza2025reasoning}, Arctic-SQL~\cite{yao2025arctic}, Think2SQL~\cite{papicchio2025think2sql}, and SQL-R1~\cite{ma2026sql}. However, these approaches primarily focus on training strategies, largely overlooking the design of the data format, a factor that is critical for SLMs due to their limited context understanding~\cite{li2024loogle}.

\section{Method}
\label{sec:method}

In this section, we present the construction of Align-SQL, as indicated in Figure~\ref{pic:overview}.
First, we introduce the column-atomic aligned representation space based on column-atomic bindings. Then, we introduce F-Schema and F-SQL to formulate schemas and SQL queries in the aligned space.
Finally, we apply SFT and GRPO to train Align-SQL with our composite reward function over the representation-aligned data.

\subsection{Column-atomic Aligned Representation}
Accurately grounding columns to their SQL occurrences is a critical challenge in Text2SQL, especially for small models with limited representational capacity. Ideally, each column should be expressed as \texttt{tableName.columnName} to avoid ambiguity, as column names often repeat across tables. However, conventional pipelines deviate from this. They represent columns only by their bare names, and target SQL queries frequently use table aliases, which disrupt direct lexical mapping and increase syntactic distance for table-column binding. For small models constrained in long-distance dependency modeling, this added distance imposes a significant burden.

Hence, we propose column-atomic binding, a new representation that stabilizes each column by explicitly linking it to its parent table.
Formally, let $\mathcal{S}$ denote a database schema, $\mathcal{T}$ its set of tables, and $\mathcal{C}_t$ the set of columns belonging to table $t \in \mathcal{T}$. 
Given a column $c \in \mathcal{C}_t$, its column-atomic binding is defined as $b(t,c) = \texttt{t.c}$.
Based on these bindings, we define a shared column-atomic representation space
\begin{equation}
    \mathcal{A}(\mathcal{S})
    =
    \left\{
        b(t,c)
        \mid
        t \in \mathcal{T},\,
        c \in \mathcal{C}_t
    \right\}.
\end{equation}
We then construct two complementary reformulations. An input-side reformulation maps the database schema into $\mathcal{A}(\mathcal{S})$, and an output-side reformulation maps the SQL query into the same space.

The column-atomic binding offers three key benefits. First, binding each column to its parent table makes the column identity locally explicit, reducing the dependency on distant table-level context. 
Second, reusing the same identifier in SQL removes redundant alias-table mappings whenever aliases are not semantically required. 
Third, the shared representation bridges schemas and SQL queries, allowing the model to learn the schema-SQL mapping more directly.

We instantiate the two reformulations through F-Schema and F-SQL. F-Schema realizes the input-side mapping by organizing every schema column around its column-atomic binding and associated metadata. F-SQL realizes the output-side mapping by resolving column references to the same bindings while removing semantically redundant aliases.

\subsection{F-Schema}
\label{sec:f_schema}
We propose F-Schema, a flattened schema representation based on column-atomic bindings. 
To form F-Schema, each atomic binding is serialized with its associated metadata, including data type, key constraints, optional column description, and example values.
The column-atomic binding field is mandatory and serves as the unique identifier of a column. The data type field provides typing information for SQL generation. Constraint fields indicate whether the column is a primary key or participates in a foreign-key relation. For foreign keys, F-Schema directly attaches the referenced column to the corresponding column-atomic binding, e.g., \texttt{FOREIGN KEY references customers.Id}. Optional descriptions are retained when available, and example values are included to help the model disambiguate semantically similar columns.
By unifying the column identifier into the column-atomic binding, F-Schema strengthens the inductive bias for schema grounding, reducing incorrect column-table associations and hallucinated schema elements.

\subsection{F-SQL}
We propose F-SQL, a SQL representation that rewrites SQL queries using the column-atomic binding to further align the output space with F-Schema. 
Existing Text2SQL datasets commonly annotate SQL queries with short table aliases, such as \texttt{T1} and \texttt{T2}. Although these aliases are syntactically valid, they are usually semantically AI-opaque and introduce an additional mapping burden for model learning. 
F-SQL removes only redundant aliases, rather than eliminating all aliases indiscriminately, and then rewrites all column references into column-atomic bindings.
F-SQL preserves aliases when they are required to maintain SQL semantics or syntactic validity, such as in self-joins and complex nested queries. 
Such cases account for only 0.51\% of the queries. Further details are provided in the supplementary material. 
Specifically, we first parse each SQL query into an abstract syntax tree and extract alias declarations from table expressions, join clauses, nested queries, and set operations. Then, each column reference is resolved according to the local query scope and replaced with its full column-atomic binding. 
We validate each rewritten query by ensuring execution consistency. A rewritten query is accepted only if it produces the same execution result as the original query. 
Queries that fail this check due to excessive SQL complexity, accounting for approximately 2.2\% of all queries, are further rewritten using DeepSeek-V4-Flash and then revalidated. Queries that cannot be successfully rewritten are retained in their original format, accounting for approximately 0.51\% of all queries.
Through this process, each SQL query is reformulated into the F-SQL representation while preserving the execution results of the original query.

\subsection{Training}
We train Align-SQL with a two-stage optimized strategy, where supervised fine-tuning first establishes the generation ability, and reinforcement learning further improves execution correctness and format adherence under the proposed representation space.

In the first phase, we fine-tune the base model using a conditional next-token prediction loss. The loss function is defined as follows:
\begin{equation}
\text{Loss} = - \mathbb{E}_{(x, y) \sim D} \left[\textstyle \sum_{t} \log P_{\theta}(y_{t} \mid x, y_{<t}) \right],
\end{equation}
where $D$ represents the training set, $x$ and $y$ are the input and output sequences, respectively, $\theta$ denotes the trainable parameters of the LLM, $y_{t}$ is the $t$-th token in the output sequence, and $y_{<t}$ represents all preceding output tokens.

In the second phase, we propose an RL strategy tailored to F-SQL. We adopt GRPO, which incurs low memory overhead and supports flexible reward design, making it well-suited for optimizing Text2SQL policy models.

\definecolor{headergray}{RGB}{230,230,230}
\begin{table*}[hptb]
    \centering
    \small
    \setlength{\tabcolsep}{0.32cm}
    \begin{tabular}{lclcclccc}
    \toprule
    \multirow{2}{*}{\textbf{Method}} 
    & \multirow{2}{*}{\textbf{Base Model}}
    & \multicolumn{2}{c}{\textbf{BIRD}}
    & \multicolumn{2}{c}{\textbf{Spider}}
    & \multicolumn{3}{c}{\textbf{Spider}} \\
    \cmidrule(lr){3-4} \cmidrule(lr){5-6} \cmidrule(lr){7-9}
    &  &Dev  &Test &Dev &Test &DK &Syn &Real. \\
    \midrule
    \rowcolor{headergray}
    \multicolumn{9}{c}{\textbf{Closed-source LLM}} \\
    GPT-4o-mini & - & 58.8 & - & 70.4 & 82.4 &73.3 &60.5 &64.4 \\
    GPT-4o & - & 61.9 & - & 70.9 & 83.2 &72.9 &59.6 &66.5  \\
    Chase-SQL~\cite{pourreza2024chase} &Gemini-1.5-pro &73.0$^{\dagger}$ &73.0$^{\dagger}$ &- &87.6$^{\dagger}$ &- &- &-  \\
    OpenSearch-SQL~\cite{xie2025opensearch} &GPT-4o &67.8 & 72.3$^{\dagger}$ &- &87.1$^{\dagger}$ &- &- &-  \\
    DeepEye-SQL~\cite{li2025deepeye} &Gemini-3-pro &73.5$^{\dagger}$ &76.6$^{\dagger}$ &- &89.8$^{\dagger}$ &- &- &-  \\
    Agentar-Scale-SQL~\cite{wang2025agentar} &Gemini-2.5-pro &74.9$^{\dagger}$ &81.7$^{\dagger}$ &- &- &- &- &-  \\
    \midrule
    \rowcolor{headergray}
    \multicolumn{9}{c}{\textbf{Open-source Model (3B)}} \\ 
    Qwen2.5-Coder-3B & - & 40.9 & - & \underline{71.4} & 72.4 &62.8 &59.4 &67.5  \\
    CodeS-3B~\cite{li2024codes} &StarCoder-3B &35.6 &- &64.7 &65.2 &52.1 &50.8 &58.3 \\
    XiYanSQL-3B~\cite{gao2024preview} & Qwen2.5-Coder-3B & \underline{50.9} & - & 70.1 & \underline{73.4} &\underline{68.1} &\underline{63.7} &\underline{68.2}  \\
    SQL-R1-3B~\cite{ma2026sql} & Qwen2.5-Coder-3B & 47.8 & - & 63.9 & 66.8 & 58.6 &56.9 &63.0 \\
    \textbf{Align-SQL\ (Ours)} & Qwen2.5-Coder-3B & \textbf{56.0} & \textbf{66.4$^{\dagger}$} & \textbf{79.7} & \textbf{79.7} &\textbf{69.9} &\textbf{67.2} &\textbf{73.4}  \\
    \midrule
    \rowcolor{headergray}
    \multicolumn{9}{c}{\textbf{Open-source Model (7B)}} \\ 
    Qwen2.5-Coder-7B & - & 52.6 & - & 73.4 & 77.7 &63.4 &66.2 &75.0  \\
    CodeS-7B~\cite{li2024codes} &StarCoder-7B &37.3 &59.2$^{\dagger}$ &67.9 &68.5 &56.4 &53.7 &61.2 \\
    SENSE-7B~\cite{yang2024synthesizing} &CodeLLaMA-7B &51.8 &\underline{59.3$^{\dagger}$} &83.2 &83.5 &\textbf{77.9} &72.6 &\underline{82.7} \\
    XiYanSQL-7B~\cite{gao2024preview} & Qwen2.5-Coder-7B & 57.4 & - &\textbf{86.7} &80.9 &\underline{77.0} &77.3 &\underline{82.7}  \\
    ROUTE-7B~\cite{qin2025route} & Qwen2.5-7B &55.9 &- &\underline{83.6} &83.7 &74.6 &\underline{77.4} &80.9 \\
    OmniSQL-7B~\cite{li2025omnisql} & Qwen2.5-Coder-7B &\underline{63.9} &\textbf{68.0$^{\dagger}$} &81.2 &83.7 &76.1 &69.7 &76.2  \\
    SQL-R1-7B~\cite{ma2026sql} & OmniSQL-7B &63.4 &- &83.4 &\underline{84.4} &74.0 &74.3 &81.7 \\
    \textbf{Align-SQL\ (Ours)} & Qwen2.5-Coder-7B & \textbf{65.0} & \textbf{68.0$^{\dagger}$} & \textbf{86.7} & \textbf{85.0} & 76.4 & \textbf{80.9} & \textbf{85.6}  \\
    
    \bottomrule
    \end{tabular}
    \caption{EX on the BIRD and Spider datasets. We reproduce the single-pass results of all open-source methods using the code and models released by the original authors. Within each open-source model group (3B/7B), the best score is in \textbf{bold} and the second-best is \underline{underlined}. \textit{Real.} denotes Spider-Realistic. $\dagger$ Results obtained with self-consistency decoding.}
    \label{table:main_result}
\end{table*}
\subsubsection{Reward Design}
To account for the characteristics of F-SQL, our reward comprises three components: the format reward, the execution reward, and the result reward.

\paragraph{Format Reward} We encourage the model to generate SQL queries that conform to the F-SQL format. If the generated query satisfies the F-SQL format, a positive format reward is assigned; otherwise, the reward is penalized. Formally,
$$
R_{\mathrm{f}} = \begin{cases}
1, & \text{satisfies the F-SQL format,} \\
-1, & \text{otherwise.}
\end{cases}
$$

\paragraph{Execution Reward} The execution reward assesses the syntactic validity of an SQL query and discourages the model from producing non-executable outputs. We further impose a runtime constraint to prevent the model from generating overly complex SQL queries:
$$
R_{\mathrm{e}} = \begin{cases}
2, & \text{executes within the time limit,} \\
0, & \text{violates the F-SQL format,} \\
-2, & \text{fails to execute or exceeds the time limit.} \\
\end{cases}
$$

\paragraph{Result Reward} The result reward is the central component, as it encourages the model to produce SQL queries that align with the true intent of the user. We use execution accuracy to compare the execution result of the candidate SQL query with the ground truth. A mismatched result is strongly penalized:
$$
R_{\mathrm{r}} = \begin{cases}
3, & \text{matches the ground truth,} \\
0, & \text{has no executable result,} \\
-3, & \text{mismatches the ground truth.}
\end{cases}
$$

The total reward is then computed as the sum of the three components:
\begin{equation}
R = R_{\mathrm{f}} + R_{\mathrm{e}} + R_{\mathrm{r}}.
\end{equation}

\subsection{Training Data Construction}
\subsubsection{Source}
We construct the training data based on the training sets of two widely adopted Text2SQL benchmarks, Spider~\cite{yu2018spider} and BIRD~\cite{li2023can}, as well as a large-scale synthetic dataset, SYNSQL-2.5M~\cite{li2025omnisql}. Spider is a cross-domain benchmark. The training set of Spider contains 169 databases spanning diverse domains and provides 7,000 samples. BIRD focuses on realistic databases. The training set of BIRD provides 69 databases and 9,428 annotated question-SQL pairs of varying difficulty. SYNSQL-2.5M is synthesized by LLMs and contains 2.5 million samples spanning over 16,000 synthetic databases.

\subsubsection{Database-Level Filtering}
We exclude databases whose schema contains no declared foreign-key constraints, despite the presence of inter-table joins in their associated SQL queries. Such a mismatch indicates that the schema does not explicitly encode the relational dependencies required to interpret these joins. Consequently, models must infer table relationships from incomplete structural information, introducing ambiguity into both training and evaluation and potentially leading to logically incorrect join paths. Therefore, we remove all databases exhibiting this inconsistency. This filtering step excludes 13 databases from the original BIRD training set.
To enhance domain diversity in SYNSQL‑2.5M, we exclude databases with similar topics. Since a large number of databases have nearly identical names, we adopt a character‑matching criterion based on database names to detect and remove near‑duplicates. This procedure ultimately keeps 1,402 unique synthetic databases.

\subsubsection{Sample-Level Filtering} 
For SYNSQL-2.5M, we randomly select 10 samples by difficulty from each database. For each remaining sample, we execute the corresponding gold SQL against the database and remove samples where the execution duration exceeds a predefined timeout threshold of 5 seconds. Such queries are typically inefficient implementations that undermine the practical utility of Text2SQL systems and may bias the model toward generating overly complex SQL queries. This step retains 5,678 samples, 7,313 samples, and 6,417 samples from the Spider, BIRD, and SYNSQL-2.5M datasets, respectively.

\section{Experiments}
\subsection{Setup}
\subsubsection{Datasets \& Evaluation}
We evaluate our method on Spider~\cite{yu2018spider} and BIRD~\cite{li2023can}, two widely adopted benchmarks, as well as Spider-DK~\cite{gan2021exploring}, Spider-Syn~\cite{gan2021robustnesstexttosqlmodelssynonym}, and Spider-Realistic~\cite{deng2021structure}, three widely used robustness benchmarks.
We use execution accuracy (EX) as the primary evaluation metric. It compares the execution result of a predicted query with that of the ground-truth query. A prediction is considered correct only when the two execution results match exactly.

\subsubsection{Implementation Settings}
We adopt the Qwen series as backbone models to validate our method. We employ LoRA during both the SFT and GRPO training stages to reduce training time and GPU memory consumption. 
All experiments are conducted on a server equipped with 2 × NVIDIA H20 GPUs (96 GB).
For both SFT and RL stages, we set the batch size to 8, the maximum sequence length to 8192, and the number of training epochs to 3. 
During the SFT stage, we set the learning rate to $1\times 10^{-5}$. The LoRA rank is set to 128 and alpha to 256.
During the GRPO stage, we set the learning rate to $3\times 10^{-6}$ and the number of rollouts to 8. The sampling temperature of the actor model is set to 0.8. The LoRA rank is set to 64 and alpha to 128. More details about datasets, baselines, and implementation settings are provided in the supplementary materials.

\subsection{Main Results}
\label{sec:main_results}

Table~\ref{table:main_result} reports the execution accuracy on BIRD, Spider, and three Spider robustness variants. Overall, Align-SQL achieves strong performance at both 3B and 7B scales, demonstrating that aligning schema inputs and SQL outputs through the column-atomic representation effectively improves Text2SQL generation.

At the 3B scale, Align-SQL significantly outperforms comparable models across all benchmarks. On Spider-Dev, Spider-Test, and BIRD-Dev, Align-SQL-3B exceeds the previous best model at the same scale, XiYanSQL, by 9.6, 6.3, and 5.1 percentage points, respectively. The gains are also consistent on the robustness benchmarks. 
On the private BIRD-Test set, following the practice of most prior work, we generate 8 candidate SQL queries and apply majority voting over their execution results. At the time of submission, Align-SQL-3B achieved 66.4\% execution accuracy, surpassing all same-scale end-to-end models on the official leaderboard\footnote{\url{https://bird-bench.github.io/}}.

At the 7B scale, Align-SQL also obtains the best overall performance among comparable models.
\ul{\textit{(1) Compared with approaches relying on large-scale data augmentation}}, Align-SQL-7B achieves superior performance using only 6.4K synthetic training samples, thus reducing the training data volume. In contrast, in addition to the training set provided by BIRD and Spider, CodeS-7B leverages over 20 GB of SQL-related corpora, OmniSQL employs 2.5 million synthetic SQL queries, and XiYanSQL uses extensive synthetic data generated  for multiple tasks.
Our striking data efficiency underscores that an explicit, well-structured schema representation can provide a stronger learning signal than sheer data quantity.
\ul{\textit{(2) Compared with methods focused on training strategies and task diversity}}, such as SENSE, ROUTE, and SQL-R1, Align-SQL-7B attains higher accuracy without complex training curricula or specialized model components.
\ul{\textit{(3) Compared with closed-source models}}, Align-SQL-7B is competitive with single-pass GPT-4o and GPT-4o-mini on several benchmarks.
Complex agent-based systems built on closed-source models, such as Chase-SQL, DeepEye-SQL, and Agentar-Scale-SQL, still achieve stronger results. However, these methods typically require multiple generation or verification steps, leading to much higher latency and token costs. In contrast, Align-SQL is an end-to-end open-source model, offering a more practical trade-off between accuracy and computational efficiency. Moreover, Align-SQL also achieves lower inference latency and costs than comparable open-source models. 
Further analysis and discussion on efficiency, the impact of self‑consistency voting, and detailed performance are provided in the supplementary materials.

\begin{table}[thpb]
\centering
\small
\setlength{\tabcolsep}{0.28cm}
\begin{tabular}{l|cc|c}
\toprule
\multirow{2}{*}{\textbf{Schema Format}} & \multicolumn{2}{c|}{\textbf{Spider}} & \textbf{BIRD} \\
&Dev  &Test &Dev \\
\midrule
\textbf{Qwen2.5-Coder-3B} &71.4 &72.4 &40.9 \\
\midrule
\quad + SFT w/ DDL Schema &76.0 &77.3 &48.7 \\
\quad + SFT w/ M-Schema &76.5 &77.8 &49.0 \\
\quad + SFT w/ MAC-SQL Schema &76.8 &76.1 &46.4 \\
\quad + SFT w/ F-Schema \& F-SQL & \textbf{79.8} & \textbf{79.5} & \textbf{53.1} \\
\midrule
\textbf{Qwen2.5-Coder-7B} &73.4 &77.7 &52.6 \\
\midrule
\quad + SFT w/ DDL Schema &80.1 &80.8 &55.3\\
\quad + SFT w/ M-Schema &79.6 &80.9 &56.3 \\
\quad + SFT w/ MAC-SQL Schema &78.5 &80.0 &54.0 \\
\quad + SFT w/ F-Schema \& F-SQL & \textbf{84.8} & \textbf{83.7} & \textbf{63.2} \\
\midrule
\textbf{DeepSeek-Coder-6.7B} &65.8 &66.7 &43.5 \\
\midrule
\quad + SFT w/ DDL Schema &67.2 &69.5 &45.1 \\
\quad + SFT w/ M-Schema &67.8 &70.1 &45.6 \\
\quad + SFT w/ MAC-SQL Schema &66.9 &69.2 &44.8 \\
\quad + SFT w/ F-Schema \& F-SQL  & \textbf{70.5} & \textbf{73.2} & \textbf{50.3} \\
\bottomrule
\end{tabular}
\caption{
Ablation on schema representation formats. All variants use the same training data (filtered BIRD \& Spider training sets and SYNSQL-6.4K) and training pipeline (SFT only) to isolate the effect of schema representation.
}
\label{table:schema_ablation}
\end{table}

\subsection{Effect of Schema-SQL Representation Alignment}
\label{sec:schema_ablation}

To isolate the effect of schema-SQL alignment, we conduct a controlled ablation study on three base models, fixing the training data and training procedure while varying only the input schema representation and output SQL format. 
Specifically, we compare our aligned F-Schema and F-SQL representations with existing schema representations, including DDL schema, MAC-SQL schema~\cite{wang2025mac}, and M-Schema~\cite{gao2024preview}. 
While some of them enrich schemas with additional structural information, they do not explicitly align the representation of schema elements in the input with their corresponding references in the output SQL. More details on the differences among these representation schemes are provided in the supplementary material.

\begin{table}[hptb]
\centering
\small
\setlength{\tabcolsep}{0.26cm}
\begin{tabular}{ll|cc|c}
\toprule
\multirow{2}{*}{\textbf{Schema Format}} & \multirow{2}{*}{\textbf{SQL Format}} & \multicolumn{2}{c|}{\textbf{Spider}} & \textbf{BIRD} \\
& &Dev  &Test &Dev \\
\midrule
DDL Schema  & Original  &76.0 &77.3 &48.7 \\
DDL Schema  & F-SQL & 76.2 & 77.5 & 48.9 \\
\midrule
F-Schema & Original   & 76.7 & 78.2 & 48.6 \\
F-Schema & F-SQL & \textbf{79.8} & \textbf{79.5} & \textbf{53.1} \\
\bottomrule
\end{tabular}
\caption{Ablation study of SQL and schema 
representations.}
\label{table:alias_ablation}
\end{table}
Table~\ref{table:schema_ablation} shows that our alignment of schema and SQL (with F-Schema and F-SQL) consistently achieves the best overall performance across models and datasets. The consistent gains across different model families indicate the broad applicability and effectiveness of representation alignment.
Notably, the improvement is especially clear on BIRD-Dev, which contains more complex schemas and stronger schema grounding challenges than Spider. This suggests the advantage of explicit schema-SQL alignment in handling more complex databases.

\begin{figure*}[hbpt]
\centering
\includegraphics[width=\textwidth]{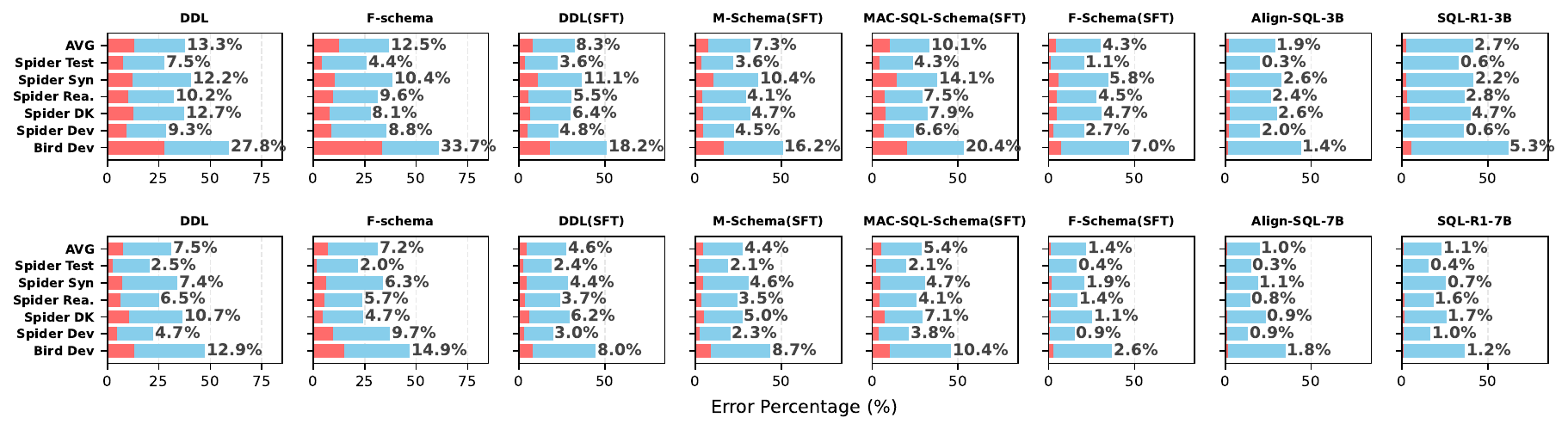}
\caption{
Schema grounding error rates (red) and semantic error rates (blue) across different methods. The first and second rows correspond to the 3B and 7B scales, respectively.
}
\label{fig:syntax_error}
\end{figure*}
Another natural concern is that the observed gains may come from either F-Schema or F-SQL alone, rather than from their alignment. Indeed, since both components adopt column-atomic bindings, their effects are naturally coupled in the full setting. To disentangle them, we further conduct a controlled ablation on Qwen2.5-Coder-3B, where we apply F-Schema and F-SQL separately.
As shown in Table~\ref{table:alias_ablation}, using F-Schema alone or F-SQL alone brings only limited changes over the corresponding baseline. In contrast, combining F-Schema with F-SQL yields the largest improvement in execution accuracy.
These results strongly confirm that the performance gain mainly comes from the alignment between F-Schema and F-SQL, rather than from either component.
The reason is that F-Schema changes the input schema into column-atomic bindings, while F-SQL enforces the same convention in the output query. Their combination creates a shared representation space between schema grounding and SQL generation, allowing the model to map schema items to SQL tokens more directly.

\subsection{Effect of Training Components}
\label{sec:component_ablation}

Table~\ref{table:component_ablation} presents an incremental ablation of the training components in Align-SQL-7B. Each row adds one component to the previous configuration.
SFT on the Spider and BIRD training sets brings substantial improvements over Qwen2.5-Coder-7B.
We further introduce SYNSQL-6.4K to increase the diversity of training samples. The results show that even a small amount of synthetic data can improve robustness and generalization. The composite reward also yields additional gains. The results indicate that GRPO is more effective for challenging databases. Overall, the ablation confirms that all training components contribute complementary improvements, with SFT establishing the generation ability, SYNSQL-6.4K enhancing robustness, and GRPO further aligning model outputs with executable and result correct queries.
Additional ablations of the GRPO reward design show that the execution and format rewards provide complementary gains, particularly on BIRD-Dev; detailed results are reported in the supplementary materials.

\subsection{Schema Grounding Error Analysis}  
\label{sec:syntax_error}
We track the schema grounding error rate across the successive training stages of Align-SQL to analyze how each component reduces such errors and improves the model's understanding of database schemas.
\begin{table}[hptb]
\centering
\resizebox{0.48\textwidth}{!}{
\begin{tabular}{l|cc|c|ccc}
\toprule
\multirow{2}{*}{\textbf{Configuration}} & \multicolumn{2}{c|}{\textbf{Spider}} & \textbf{BIRD} & \multicolumn{3}{c}{\textbf{Spider}} \\
&Dev  &Test &Dev &DK &Syn &Real.\\
\midrule
Qwen2.5-Coder-7B & 73.4 & 77.7 & 52.6 &63.4 &66.2 &75.0 \\
\quad + SFT w/ Spider \& BIRD & 79.7 & 80.3 & 58.9 &68.6 &68.8 &75.4 \\
\quad + SFT w/ filt. Spider \& BIRD &79.9 &82.7 &60.0 &69.7 &70.6 &77.2 \\
\quad + SFT w/ SYNSQL-6.4K &84.8 &83.7 &63.2 &74.6 &79.1 &83.3\\
\quad + GRPO & \textbf{86.7} & \textbf{85.0} & \textbf{65.0} &\textbf{76.4} &\textbf{80.9} &\textbf{85.6}\\
\bottomrule
\end{tabular}
}
\caption{
The incremental ablation of training components with Align-SQL-7B. \textit{filt.} refers to training sets after filtering.
}
\label{table:component_ablation}
\end{table}
Figure~\ref{fig:syntax_error} reports the schema grounding error rates of different models on six datasets. We find that:
\ul{\textit{(1) F-Schema reduces schema grounding errors on average even without additional training}}. For both 3B and 7B models, F-Schema reduces schema grounding errors on all datasets except Bird-Dev.
\ul{\textit{(2) SFT substantially reduces schema grounding errors.}} Compared with other schema representations, F-Schema combined with F-SQL achieves lower grounding error rates on almost all datasets. The reduction is especially clear at the 3B scale, suggesting that input-output representation alignment is more important when the model has weaker learning and schema understanding capabilities.
\ul{\textit{(3) GRPO further decreases schema grounding errors.}} Since schema grounding errors often lead to non-executable SQL queries, the execution reward in GRPO explicitly penalizes such failures and encourages the model to generate valid schema references.
\ul{\textit{(4) Compared with state-of-the-art baselines, Align-SQL achieves lower or comparable schema grounding error rates and higher execution accuracy while using less training data.}} This suggests that reducing schema grounding errors is not in conflict with improving semantic correctness. Instead, better schema grounding provides a stronger foundation for generating SQL queries that are executable and semantically aligned with user questions. Further detailed error analysis and case studies are provided in the supplementary materials.

\section{Conclusion}
In this paper, we identify the representational mismatch between database schemas and SQL queries in Text2SQL. 
Therefore, we introduce F-Schema and F-SQL, which align schema inputs and SQL outputs through shared column-atomic bindings. Based on the reformulated data, we train Align-SQL with SFT and GRPO under a tailored reward function. Experiments on seven datasets show that Align-SQL achieves strong performance at both 3B and 7B scales with less synthetic data. Ablation analysis further confirm that schema-SQL alignment effectively reduces schema grounding errors and improves SQL generation.

\clearpage
\bibliography{aaai2026}

\end{document}